\documentclass[letterpaper]{article} 
\usepackage{aaai2027}  
\usepackage[hyphens]{url}  
\usepackage{graphicx} 
\usepackage{natbib}  
\usepackage{caption} 
\usepackage{booktabs}
\usepackage{amsmath}
\title{\includegraphics[height=1em]{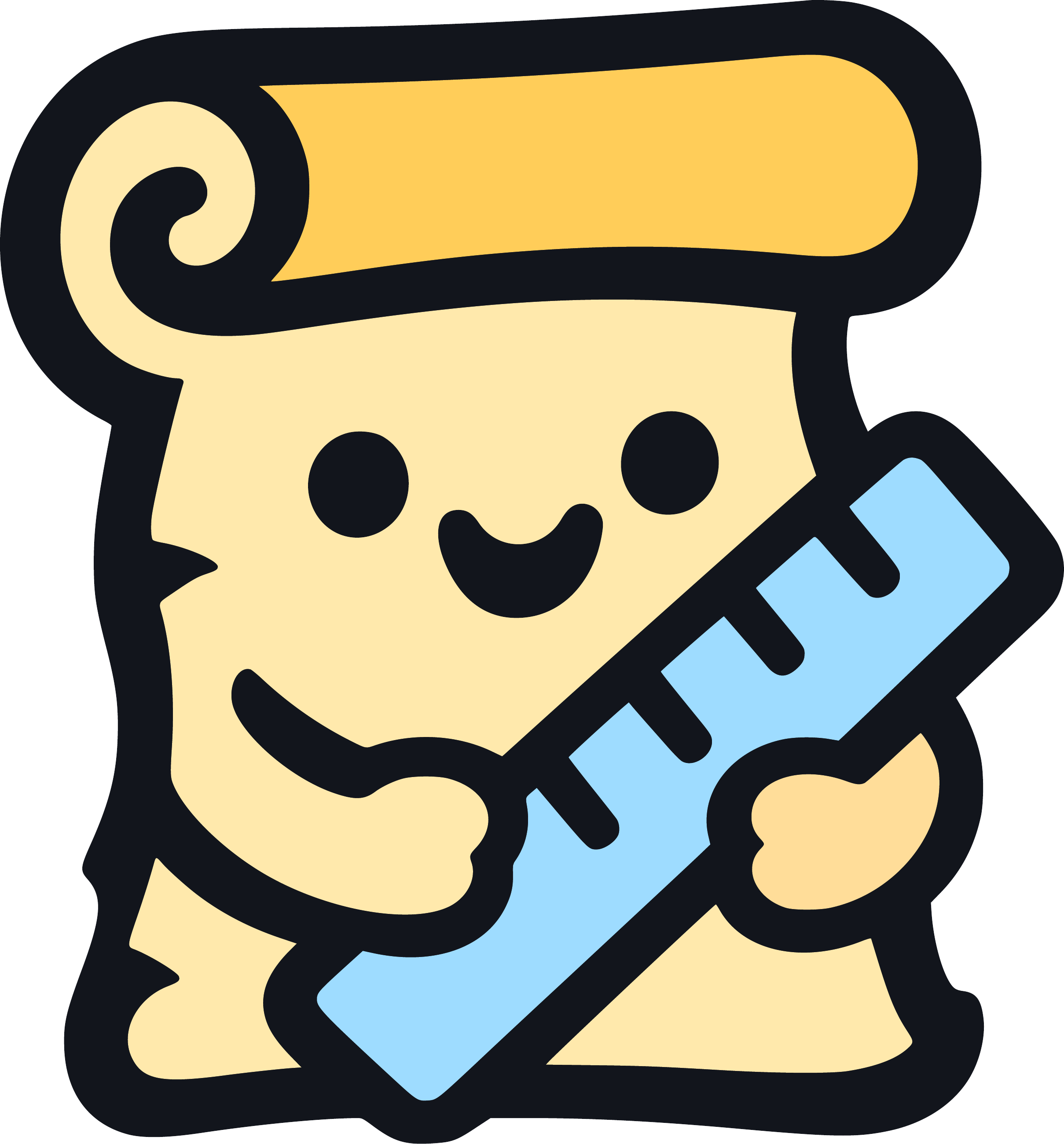}~HistCaliper: A Scholar-Calibrated LLM Framework for\\
Quantitative Historical Analysis via Idea Graph Induction}
\author{%
    Yating Pan\textsuperscript{\rm 1,3},
    Qi Su\textsuperscript{\rm 2,3}\thanks{Corresponding authors: Jun Wang and Qi Su.},
    Jun Wang\textsuperscript{\rm 1,3}\footnotemark[1]
}
\affiliations{%
    \textsuperscript{\rm 1}Department of Information Management, Peking University\\
    \textsuperscript{\rm 2}School of Foreign Languages, Peking University\\
    \textsuperscript{\rm 3}Research Center of Digital Humanities, Peking University\\
    ytpan25@stu.pku.edu.cn, sukia@pku.edu.cn, junwang@pku.edu.cn
}

\begin{document}
\maketitle

\begin{abstract}
Large language models (LLMs) now support quantitative history through information extraction and data analysis, especially in intellectual history. Yet three limitations hinder their adoption in historical research: existing work (i) operationalizes ideas as lexical forms rather than the broader, more abstract constructs historians study; (ii) stays confined to information extraction or diachronic case studies, leaving long-horizon historical patterns out of reach; and (iii) rarely traces findings back to sources for interpretation. To address these gaps, we propose HistCaliper, a scholar-calibrated, LLM-driven framework for large-scale idea graph induction and quantitative historical analysis. Guided by a research protocol reconciled among domain scholars, LLMs induce source-grounded idea graphs from historical texts, which HistCaliper organizes into macro-level representations with computable features for long-horizon historical discovery. We apply it to Chinese and Latin classics spanning 2,500 years. On a gold benchmark annotated by human experts, it substantially outperforms general and domain-specific information extraction and LLM prompting baselines on all metrics, improving entity and evidence $F_1$ by 6.2 and 10.0 points and more than doubling relation $F_1$ over the strongest baselines, with consistent gains across eight LLMs. In large-scale historical analysis, it provides strong support for three well-known propositions, backed by computed evidence and located sources. HistCaliper thus moves LLM-driven historical research toward a scholar-centered, traceable paradigm at scale.
\end{abstract}

\begin{links}
    \link{Code}{https://github.com/YatingPan/HistCaliper}
    \link{Data}{https://huggingface.co/datasets/YatingPan/HistCaliper_IdeaGraph}
\end{links}

\section{Introduction}
\label{sec:intro}

Computational methods have long supported quantitative history \citep{underwood2019distant,guldi2023dangerous}, and large language models (LLMs) are now among its working tools \citep{ziems2024can}. They turn historical documents into structured data on persons, places and events \citep{tang2024chisiec}, and trace how particular terms change in meaning \citep{periti2024survey}. Their reach extends to intellectual history, a central branch of history that asks how ideas emerge, recombine and travel across texts and centuries \citep{lovejoy1936,skinner1969}. Here recent work ranges from multi-layered analysis of single texts, through knowledge graphs of scholarly debates and datasets of philosophical intertextuality, to mapping idea change across concepts and corpora \citep{zeng2024histolens,schimmenti2025kgheritage,yang2025interideas,jing2026histlens}.

Despite this progress, three main limitations remain. First, ideas are often operationalized as lexical forms for ease of recognition: diachronic semantic models track an idea through given words or phrases \citep{hamilton2016diachronic}, and extraction methods match it against a predefined vocabulary or concept inventory \citep{doerr2003cidoc,ziems2024can}, whereas historians study broader, more abstract constructs that no word list delimits \citep{koselleck2004futures,jacobs2021measurement}. Second, existing work stays confined to information extraction or diachronic case studies. Extracted entities and relations remain raw data, short of historical computation and analysis \citep{tang2024chisiec,zhang2024edc,mo2025kggen}, and case studies stay local to one concept or period, whereas historians seek long-horizon findings and inferences. Third, findings are rarely traced back to their sources: results appear as corpus-level trends, trajectories or visualizations \citep{garg2018word,zeng2024histolens,jing2026histlens}, yet a historian accepts a pattern only after returning to and interpreting the passages behind it \citep{grimmer2013text}. Together, they hinder the adoption of LLMs as a genuine method of historical research.

To address these gaps, we propose HistCaliper, a scholar-calibrated, LLM-driven framework for large-scale idea graph induction and quantitative historical analysis. At its core is a research protocol iteratively reconciled among domain scholars, which specifies how ideas and their relations are defined, delimited and evidenced. It calibrates LLMs to the knowledge and judgment of historians, making abstract, interpretation-dependent ideas extractable and analyzable. Guided by this protocol, LLMs induce source-grounded idea graphs from historical texts. Combining network analysis, semantic computation and temporal ordering, HistCaliper organizes them into macro-level representations such as thought communities, concept clusters and idea lineages, whose computable features support long-horizon historical discovery. Each macro-level result can be located in specific ideas and relations and traced to source passages, so the whole analysis stays interpretable.

We apply HistCaliper to Chinese and Latin classics spanning 2,500 years. On \textsc{IdeaGraph-Gold}, a bilingual gold benchmark annotated by human experts, it substantially outperforms general information extraction \citep{lu2022uie,wei2023chatie,zhang2024edc,goel2025langextract}, domain-specific extraction \citep{doerr2003cidoc,schimmenti2025kgheritage} and LLM prompting baselines \citep{wei2022cot,wang2023selfconsistency} on all metrics, improving entity and evidence $F_1$ by 6.2 and 10.0 points and more than doubling relation $F_1$ over the strongest baselines. Across eight open- and closed-source LLMs from four providers, the three scores gain up to 26.9, 31.7 and 27.1 points over direct prompting. With induction validated, HistCaliper further builds the corpus-wide \textsc{IdeaGraph-Silver} of 361,590 entities and 390,393 relations, organizes it into communities, clusters and lineages, and measures how ideas divide, diversify and persist. These measurements provide strong support for three well-known propositions, on the Tang--Song transition \citep{naito1922}, the Axial Age \citep{jaspers1953axial} and the Renaissance \citep{burckhardt1860,haskins1927}, backed by statistical analyses and by the ideas and sources located behind each conclusion.

Our main contributions are:
\begin{itemize}
\item We propose HistCaliper, a scholar-calibrated, LLM-driven framework that connects idea graph induction with traceable quantitative historical analysis.
\item We construct \textsc{IdeaGraph-Gold}, an expert-annotated bilingual benchmark, and \textsc{IdeaGraph-Silver}, a large-scale idea graph of Chinese and Latin classics.
\item We present a large-scale, source-traceable analysis of three well-known historical propositions.
\end{itemize}

\section{Related Work}
\label{sec:related}

\paragraph{Semantic modeling of ideas.} Computational work on ideas mostly follows their wording. Diachronic embeddings compare words across time \citep{hamilton2016diachronic}, while contextualized models and LLMs cluster usages into senses or code concepts from definitions \citep{periti2024survey,ziems2024can}. HistLens goes further, decomposing concepts into sparse interpretable features whose trajectories can be compared across concepts and corpora \citep{jing2026histlens}. Yet each starts from predefined targets, whereas historians study broader, more abstract ideas with no fixed term \citep{skinner1969,koselleck2004futures}. HistCaliper instead induces the ideas themselves.

\paragraph{Extraction and graph induction.} Extraction turns text into structured records. Historical extraction adapts entities and relations to language change \citep{ehrmann2023survey,tang2024chisiec}, and general extraction offers transferable schemas \citep{lu2022uie,wei2023chatie} and text-to-graph construction \citep{zhang2024edc,mo2025kggen}. Closest to our setting, GoLLIE shows that annotation guidelines improve zero-shot extraction \citep{sainz2024gollie}, and ATR4CH couples heritage ontologies with LLMs to capture scholarly debates \citep{doerr2003cidoc,schimmenti2025kgheritage}; others extract concepts and intertextual links \citep{han2025conceptmap,yang2025interideas}. Yet these systems target determinate referents, are evaluated passage by passage, and stop once the graph is built. HistCaliper carries the graph into macro-level representation and measurement.

\paragraph{Quantitative history and source tracing.} Quantitative history draws macro patterns from corpora, from literary and political records \citep{underwood2019distant,guldi2023dangerous} to stereotypes tracked through embeddings \citep{garg2018word} and LLM-based multi-layered analysis \citep{zeng2024histolens}. They count as evidence only if the measure is valid \citep{jacobs2021measurement,grimmer2013text}, the result robust to analytic choices \citep{steegen2016multiverse} and, for historians, read in context and traceable to sources \citep{lovejoy1936,skinner1969,koselleck2004futures}. Few pipelines keep that path open. HistCaliper traces each result to its sources and tests it on three historical propositions.

\begin{figure*}[t]\centering
\includegraphics[width=\textwidth]{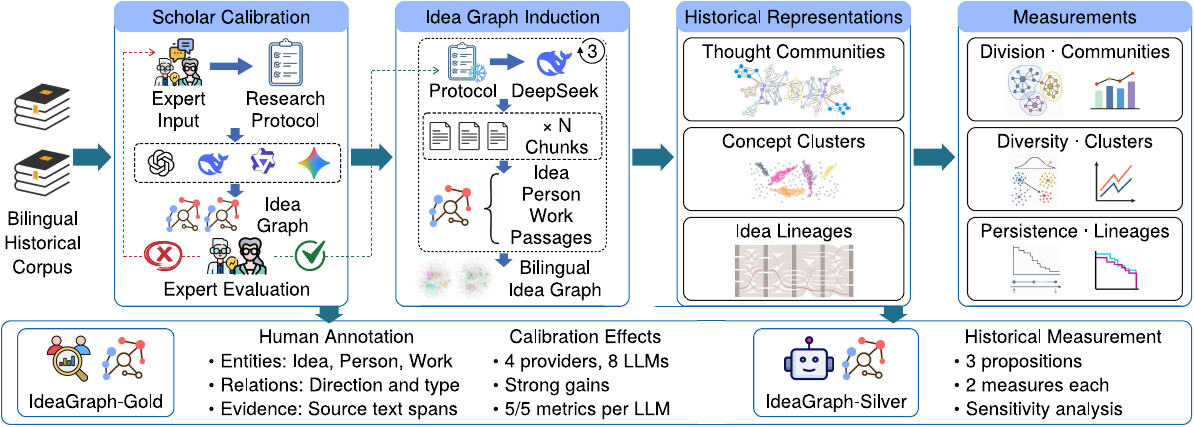}
\caption{Overview of HistCaliper. Domain scholars reconcile a research protocol that guides LLMs in inducing source-grounded idea graphs from historical texts. The graphs are organized into thought communities, concept clusters and idea lineages, on which measurements of division, diversity and persistence are computed.}
\label{fig:overview}
\end{figure*}

\section{HistCaliper}
\label{sec:method}

HistCaliper proceeds in four stages (Figure~\ref{fig:overview}): scholar calibration, idea graph induction, macro-level historical representation and historical measurement.

\subsection{Scholar calibration: a research protocol reconciled among domain scholars}
\label{sec:method-calibration}

Scholar calibration turns the judgment of historians into a research protocol that an LLM can follow. Two domain scholars, one a historian of East Asia and one of the Greco-Roman world, each draft a protocol from their own sources. They reconcile the drafts over Delphi-style rounds of written feedback and discussion \citep{dalkey1963experimental}. The shared draft is then calibrated in a loop: several LLMs induce graphs under it on a development set (Section~\ref{sec:setup-data}), the scholars evaluate them, and rules whose failures recur are revised until both accept every rule. The resulting protocol $P$ consists of five modules. \emph{Source identification} states which persons and works are recorded as sources, including unnamed speakers and variant names. \emph{Idea individuation} defines the \textsc{Idea}, a claim, distinction, norm or explanatory principle that another passage could affirm or deny, and states how claims are split, merged and phrased. \emph{Attribution} decides whose view a claim is, separating what a source asserts from what it reports. \emph{Argument reconstruction} states when two ideas are linked and in which direction. \emph{Evidence grounding} requires every object to quote the passage that licenses it. Because $P$ is a readable document, historians can inspect it, apply it by hand and contest any single rule.

\subsection{Idea graph induction: source-grounded graphs from historical texts}
\label{sec:method-induction}

All texts are cleaned, normalized and segmented into chunks. Guided by $P$, an LLM reads each chunk and returns a graph with three entity types, \textsc{Idea}, \textsc{Person} and \textsc{Work}, and six relation types. Two relations attribute an idea to a source: \emph{holds} marks a position the source asserts, and \emph{reports} a position it ascribes to someone else. Four relations connect ideas through argument: \emph{grounds}, \emph{qualifies}, \emph{opposes} and \emph{elaborates}. Each entity and relation quotes the passage that licenses it. At corpus scale we run induction three times per chunk, keep the objects on which at least two runs agree, verify each against its cited text, and merge entities across chunks and works. Applied to our corpora, the procedure yields \textsc{IdeaGraph-Silver} (Section~\ref{sec:setup-data}).

\subsection{Macro-level historical representations}
\label{sec:method-repr}

\textsc{IdeaGraph-Silver} records what individual passages claim, and historical questions concern larger units. Drawing on the history of ideas, HistCaliper builds three complementary representations of the graph. Thought communities capture who exchanges ideas with whom, concept clusters which ideas share a common core, and idea lineages how ideas are handed down. The first is relational, the second semantic and the third temporal.

\paragraph{Thought communities.} Ideas take shape within communities whose members exchange and contest them \citep{fleck1979genesis,zerubavel1997social}. We recover such communities by network analysis, applying Leiden community detection \citep{traag2019leiden} to the weighted graph of ideas, persons and works in each language.
A community gathers the thinkers, texts and ideas most densely bound by attribution and argument, the computational counterpart of a school or tradition, and shows how an intellectual field is divided.

\paragraph{Concept clusters.} The same elemental concept recurs across schools, disciplines and periods in different formulations \citep{lovejoy1936,mandelbaum1965history}. We capture this recurrence by embedding the title and description of every idea with BGE-M3 \citep{chen2024bgem3} and grouping the vectors into 64 clusters with $k$-means \citep{lloyd1982kmeans} within each language.
A cluster gathers the ideas that express one concept across authors and communities, and the profile $p_w$ of a work is the distribution of its ideas over clusters. Clusters show what a period thinks about.

\paragraph{Idea lineages.} An idea has a history that runs through successive authors, and each link in it has to be shown in the texts \citep{lovejoy1936,skinner1969}. We link semantically close ideas by different authors into dated chains \citep{johnson2019faiss} and keep chains with at least three ideas from two or more authors, which yields 274 Chinese and 525 Latin lineages. A lineage marks the continuity of an idea over time, and its passages document each act of reception. Lineages show which ideas persist, lapse and return.

\subsection{Historical measurements and evidence tracing}
\label{sec:method-measure}

These representations support many measurements. We present three families, each answering a question historians ask of one representation. All are computed over 200-year windows for long-run trends and over exact period boundaries for comparisons between eras.

\paragraph{Division of thought communities.} Of communities, historians ask how divided or interconnected an intellectual field is. For the relations $E_t$ attested in window $t$, the share of cross-community links
\[
X(t)=|E_t|^{-1}\!\!\sum_{(u,v)\in E_t}\!\!\mathbf{1}[c_u\neq c_v]
\]
counts the relations whose endpoints lie in different communities, where $c_u$ is the community of endpoint $u$. $X$ rises as schools engage one another.

\paragraph{Diversity of concept clusters.} Of clusters, historians ask how broad the thought of a period is and whether its subjects are taken up again. Diversity $H(t)$ is the normalized entropy of ideas over the clusters occupied in $t$ and grows as attention spreads over more subjects. Recurrence $S_w$ averages $p_w^\top p_v$ over works $v$ by other authors written 200 to 600 years after $w$, the chance that a later work addresses the same subject.

\paragraph{Persistence of idea lineages.} Of lineages, historians ask how long ideas last and whether dormant ideas come back. Median lifespan $L(t)$ is the Kaplan--Meier median \citep{kaplan1958km} for lineages first attested in $t$. Reactivation $R_{\mathrm{skip}}(t)$ is the share of active lineages that return after a silence of 400 years or more and is high when a period reaches back to earlier thought.

\paragraph{Evidence tracing.} Every measurement is computed from memberships in communities, clusters or lineages. Each member is an idea or a relation that stores its chunk and character span, so any macro-level value can be opened step by step down to the source text.

\section{Experimental Setup}
\label{sec:setup}

We evaluate HistCaliper on two fronts: scholar-calibrated idea graph induction with LLMs, and large-scale historical analysis.

\subsection{Corpora and datasets}
\label{sec:setup-data}

\paragraph{Corpora.} We use two collections that are authoritative in historical scholarship: 243 works from the \emph{Bibliography of Major Chinese Scholarly Works} \citep{zhongguo1992bibliography} and 635 works from The Latin Library \citep{carey2026latinlibrary}. Segmented into chunks of 1,000 tokens with an overlap of 100, they yield 35,363 Chinese and 33,696 Latin chunks, two corpora of similar size and historical coverage.

\paragraph{\textsc{IdeaGraph-Gold} and \textsc{IdeaGraph-Silver}.} We randomly sample 831 chunks from 280 works, and two domain scholars annotate the idea graph of each. The resulting \textsc{IdeaGraph-Gold} contains 9,960 ideas, 7,220 persons, 1,613 works and 12,933 relations, each paired with the source passage that licenses it. Its development set of 167 chunks (92 Chinese, 75 Latin) serves to iterate the protocol and select the LLM, and its test set of 664 chunks (366 Chinese, 298 Latin) to compare HistCaliper with other extraction methods. Under the final protocol, the selected LLM then induces the idea graph of the full corpus. The resulting \textsc{IdeaGraph-Silver} contains 285,221 ideas, 76,369 persons and works, and 390,393 relations, and is the basis of the large-scale historical analysis.

\subsection{Evaluating idea graph induction}
\label{sec:setup-induction}

This part measures how well a system turns a chunk of text into an idea graph.

\paragraph{Metrics.} We adopt the entity and relation $F_1$ standard in information extraction and refine it for historical texts, reporting micro $F_1$ for all entities, for ideas as the abstract entities of chief interest, for directed relations and for source evidence. Under the protocol an LLM distills an idea in its own words, which is closer to the ideas historians study than a lexical span. A predicted idea therefore counts as a hit when its BGE-M3 cosine similarity to a reference idea reaches 0.70 under one-to-one Hungarian assignment \citep{kuhn1955hungarian}. Persons and works are matched to reference names after normalization and disambiguation, and a relation is correct when its source, target and semantic label agree with a reference edge. Evidence $F_1$ measures whether an extracted object can be traced to the right passage. Each matched object $i$ contributes the character-level overlap $f_i$ between its predicted and reference quotations, and $F_{1,\mathrm{ev}}=2\sum_i f_i/(N_{\mathrm{pred}}+N_{\mathrm{ref}})$ is computed for ideas (I-Ev.) and for relations (R-Ev.).

\paragraph{LLM selection.} While the protocol is iterated on the development set, we also select the LLM. We test eight models from four providers on the metrics above: DeepSeek V4 Flash and V4 Pro \citep{deepseek2026v4}, Gemini 3.6 Flash \citep{google2026gemini36} and 3.8 Flash \citep{google2026gemini38}, GPT-5.6 Sol \citep{openai2026gpt56} and GPT-6 Sol \citep{openai2026gpt6}, and Qwen 3.7 Flash \citep{alibaba2026qwen37flash} and 3.7 Max \citep{alibaba2026qwen37}. Each is run with the protocol and with the protocol-free methods of direct prompting and CoT defined below.

\paragraph{Baselines.} On the test set we compare HistCaliper with three families of baselines. General information extraction comprises a schema-guided LLM \citep{lu2022uie}, ChatIE \citep{wei2023chatie}, EDC \citep{zhang2024edc} and LangExtract \citep{goel2025langextract}. Domain-specific extraction comprises a CIDOC CRM adaptation \citep{doerr2003cidoc} and an ATR4CH-style pipeline \citep{schimmenti2025kgheritage}. LLM prompting comprises direct prompting with the task description and schema, chain of thought (CoT) \citep{wei2022cot}, one-shot prompting, and self-consistency with five samples and voting \citep{wang2023selfconsistency}. HistCaliper uses the final protocol and the selected LLM, and for fairness every baseline runs on the same LLM and decoding settings.

\paragraph{Ablation.} To assess what each part of scholar calibration contributes, we remove one of the five protocol modules (Section~\ref{sec:method-calibration}) at a time on the test set. All variants use the selected LLM.

\subsection{Evaluating large-scale historical analysis}
\label{sec:setup-history}

This part asks whether the macro-level representations built on \textsc{IdeaGraph-Silver} are robust, and whether their measurements agree with what historians have established.

\paragraph{Historical representations.} Each representation depends on its settings, so we rebuild it under alternative settings and assess how far its measurement moves \citep{steegen2016multiverse}. For thought communities we replace Leiden with Louvain \citep{blondel2008louvain} and vary the resolution (0.7 and 1.5 against 1.0). For concept clusters we vary the number of clusters (32 and 128 against 64) and replace $k$-means with HDBSCAN \citep{mcinnes2017hdbscan}. For idea lineages we vary the cosine cutoff (0.70 and 0.80 against 0.75). Each alternative is compared with the default on the measurement it produces.

\paragraph{Long-horizon historical propositions.} We test the accuracy and reliability of HistCaliper for quantitative history on three well-known long-horizon propositions. Each is translated into measurements that should be higher in its focal period, and it is supported when they are.

\emph{Tang--Song transition.} Chinese thought was reorganized between the Tang and the Song, as new Confucian schools engaged one another and reclaimed pre-Qin ideas \citep{naito1922,bol2008neoconfucianism}. Denser exchange across thought communities and the return of dormant idea lineages should follow. We compare cross-community links $X$ and reactivation $R_{\mathrm{skip}}$ between the Tang (618--907; 32,934 relations, 98 active lineages) and the Song (960--1279; 52,491 relations, 108 active lineages).

\emph{Axial Age.} The thought formed in 800--200 BCE founded later intellectual development \citep{jaspers1953axial}. Ideas first formed then should persist exceptionally long. We compare median lifespan $L$ between lineages first attested in this period (14 Chinese, 2 Latin) and later ones (260 Chinese, 523 Latin), and recurrence $S$ between the works of the two cohorts.

\emph{Renaissance.} The Renaissance revived the thought of classical antiquity \citep{burckhardt1860,celenza2017intellectual}. Classical ideas should re-enter argument, and works should turn to classical authors. We compare the long fifteenth century (1350--1525; 21 active lineages, 34 works) with the long twelfth (1050--1250; 91 active lineages, 88 works) \citep{haskins1927} on $J$, the share of active lineages that carry a witness from 100 BCE--100 CE and take part in an argumentative relation, and on $A$, the share of works that link an idea to a named author of that period.

\section{Results and Discussion}
\label{sec:results}

\subsection{Scholar calibration robustly improves idea graph induction across LLMs}
\label{sec:res-llm}

\begin{figure}[t]\centering
\includegraphics[width=\columnwidth]{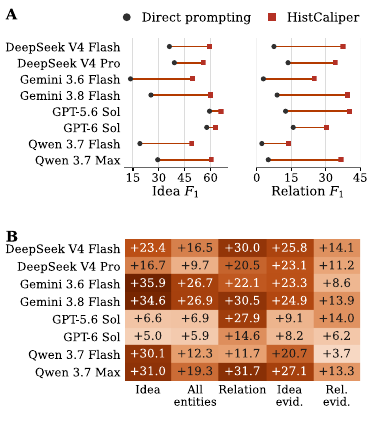}
\caption{Eight LLMs on the 164 development chunks (89 Chinese, 75 Latin) with complete outputs from every model. A shows idea and relation $F_1$ (\%) for direct prompting and HistCaliper. B shows gains over direct prompting in percentage points.}
\label{fig:transfer}
\end{figure}

HistCaliper improves idea graph induction for all eight LLMs from four providers (Figure~\ref{fig:transfer}). Compared with direct prompting and CoT, the two prompts that omit the protocol (Section~\ref{sec:setup-induction}), every model gains on entities, relations and their evidence. Over direct prompting, entity $F_1$ rises by 5.9 to 26.9 points and idea $F_1$ by 5.0 to 35.9 points, with five models gaining more than 20 points on ideas. Relations benefit most: six models gain more than 20 points, up to 31.7. Idea evidence $F_1$ also rises by more than 20 points for six models. The lead holds at every matching threshold from 0.60 to 0.90 in steps of 0.05.

Two patterns stand out. On idea $F_1$ (Figure~\ref{fig:transfer}A), the Gemini and Qwen models, which recover the fewest ideas under direct prompting, gain the most with scholar calibration, by 30.1 to 35.9 points. On relation $F_1$ the gain is large for nearly every model, because a correct relation requires an LLM to identify the source and the target, connect them in the right direction and assign the right semantic label. HistCaliper thus strengthens LLMs on two fronts: inducing abstract ideas, and reasoning over complex relations among historical entities.

Balancing quality and cost, we select DeepSeek V4 Flash for the experiments below and for inducing \textsc{IdeaGraph-Silver} over the full Chinese and Latin corpora.

\subsection{HistCaliper substantially outperforms all baselines}
\label{sec:res-baselines}

\begin{table*}[t]\centering\small
\setlength{\tabcolsep}{3.4pt}
\begin{tabular}{lrrrrrrrrrrrrrrr}
\toprule
 & \multicolumn{5}{c}{Pooled} & \multicolumn{5}{c}{Chinese} & \multicolumn{5}{c}{Latin} \\
\cmidrule(lr){2-6}\cmidrule(lr){7-11}\cmidrule(lr){12-16}
System & Idea & All & Rel. & I-Ev. & R-Ev. & Idea & All & Rel. & I-Ev. & R-Ev. & Idea & All & Rel. & I-Ev. & R-Ev. \\
\midrule
Schema-guided LLM & 50.8 & 52.5 & 16.2 & 29.6 & 8.5 & 50.0 & 51.4 & 15.7 & 27.5 & 8.6 & 52.2 & 54.6 & 17.3 & 33.4 & 8.2 \\
ChatIE & 48.0 & 58.0 & 10.1 & 29.8 & 5.6 & 48.1 & 58.1 & 9.5 & 27.9 & 5.3 & 47.9 & 57.8 & 11.4 & 33.4 & 6.0 \\
EDC & 38.3 & 49.7 & 6.4 & 20.6 & 3.5 & 43.7 & 51.1 & 8.0 & 23.5 & 4.5 & 24.7 & 46.2 & 3.0 & 13.1 & 1.2 \\
LangExtract & 56.9 & 56.8 & 16.5 & 35.3 & 8.1 & 56.7 & 56.6 & 15.8 & 34.5 & 8.3 & 57.2 & 57.3 & 17.5 & 36.5 & 7.7 \\
\midrule
CIDOC CRM & 41.0 & 50.8 & 9.2 & 22.4 & 5.0 & 40.7 & 50.5 & 9.4 & 21.1 & 5.2 & 41.6 & 51.4 & 8.8 & 24.9 & 4.6 \\
ATR4CH-style & 49.8 & 52.2 & 14.4 & 29.2 & 7.5 & 50.3 & 52.6 & 14.6 & 28.4 & 7.8 & 48.9 & 51.5 & 14.0 & 30.7 & 6.9 \\
\midrule
Direct prompting & 39.0 & 49.2 & 8.2 & 19.2 & 4.2 & 38.2 & 48.5 & 7.4 & 17.3 & 3.9 & 40.6 & 50.5 & 9.6 & 22.8 & 4.8 \\
CoT & 40.3 & 50.1 & 8.5 & 19.8 & 4.2 & 39.8 & 49.7 & 8.1 & 18.1 & 4.2 & 41.2 & 51.0 & 9.1 & 22.8 & 4.2 \\
One-shot & 52.9 & 55.0 & 14.6 & 29.0 & 7.5 & 52.4 & 54.6 & 13.5 & 26.1 & 7.1 & 53.9 & 55.9 & 16.6 & 34.7 & 8.3 \\
Self-consistency & 13.7 & 39.5 & 2.6 & 8.5 & 1.4 & 16.1 & 40.2 & 2.9 & 9.8 & 1.7 & 9.2 & 37.9 & 2.0 & 6.1 & 0.8 \\
\midrule
HistCaliper & \textbf{61.7} & \textbf{64.2} & \textbf{36.6} & \textbf{45.3} & \textbf{18.0} & \textbf{60.3} & \textbf{62.7} & \textbf{34.4} & \textbf{43.4} & \textbf{16.9} & \textbf{64.8} & \textbf{67.6} & \textbf{41.1} & \textbf{49.4} & \textbf{20.2} \\
\bottomrule
\end{tabular}
\caption{Idea graph induction $F_1$ (\%) on the test set (366 Chinese and 298 Latin chunks), with all systems on DeepSeek V4 Flash. Rows are grouped into general information extraction, domain-specific extraction, LLM prompting and HistCaliper. Idea and All give $F_1$ for ideas and for all entities, Rel.\ for relations, and I-Ev.\ and R-Ev.\ evidence $F_1$ for ideas and relations. Bold marks the best score.}
\label{tab:induction}
\end{table*}

Table~\ref{tab:induction} reports idea graph induction on the test set. HistCaliper outperforms every baseline family on entities, relations and evidence, overall and in each language. Over the strongest baseline on each score, entity $F_1$ rises from 58.0 to 64.2, idea $F_1$ from 56.9 to 61.7 and relation $F_1$ from 16.5 to 36.6, while idea and relation evidence $F_1$ rise from 35.3 to 45.3 and from 8.5 to 18.0. Relation $F_1$ and relation evidence $F_1$ thus more than double. In line with the comparison across LLMs (Section~\ref{sec:res-llm}), HistCaliper markedly strengthens reasoning over complex, structured historical knowledge. Its progress in tracing claims to their sources also delivers the interpretability that historians require.

The three baseline families differ in what they recover. Among general information extraction methods, the schema-guided LLM and LangExtract are the most balanced, and ChatIE attains the highest baseline entity $F_1$ (58.0) through type-by-type queries while recovering few relations (10.1). Domain-specific extraction is comparable on entities, and the CIDOC CRM adaptation scores far lower on ideas (41.0) than on all entities (50.8): methods built to record concrete heritage information and to organize knowledge capture persons and works more readily than abstract ideas. Among LLM prompting strategies, CoT gains at most 1.3 points over direct prompting, so step-by-step reasoning alone brings little progress in the induction of abstract ideas and structured reasoning over them. One-shot prompting improves clearly on direct prompting in ideas, relations and evidence. Its demonstration, a single worked example in which a person holds an idea, shows the LLM what counts as an idea and how it is tied to its holder. A single example conveys part of this judgment, and its relation $F_1$ (14.6) is less than half of what the full protocol achieves. Self-consistency scores lowest. It votes over five outputs by entity name, and an LLM phrases the same idea differently in each run, so few ideas gather a majority. Voting over ideas grouped by meaning restores idea $F_1$ from 13.7 to 58.0.

\begin{table}[t]\centering\small
\setlength{\tabcolsep}{3.2pt}
\begin{tabular}{lrrrrr}
\toprule
Protocol & Idea & All & Rel. & I-Ev. & R-Ev. \\
\midrule
HistCaliper & 61.7 & 64.2 & 36.6 & 45.3 & 18.0 \\
w/o source identification & 63.1 & 58.2 & 26.6 & 47.1 & 15.0 \\
w/o idea individuation & 57.4 & 61.8 & 32.6 & 38.7 & 16.3 \\
w/o attribution & \textbf{64.8} & \textbf{65.0} & 18.8 & \textbf{47.7} & 10.1 \\
w/o argument reconstruction & 61.5 & 63.3 & \textbf{38.3} & 45.8 & \textbf{18.8} \\
w/o evidence grounding & 63.3 & 64.7 & 36.5 & 40.6 & 15.4 \\
\bottomrule
\end{tabular}
\caption{Ablation of protocol modules on the test set (w/o: without), with scores as in Table~\ref{tab:induction}. Bold marks the best score in each column.}
\label{tab:ablation}
\end{table}

\subsection{Protocol modules contribute to different parts of the graph}
\label{sec:res-ablation}

\begin{figure*}[t]\centering
\includegraphics[width=\textwidth]{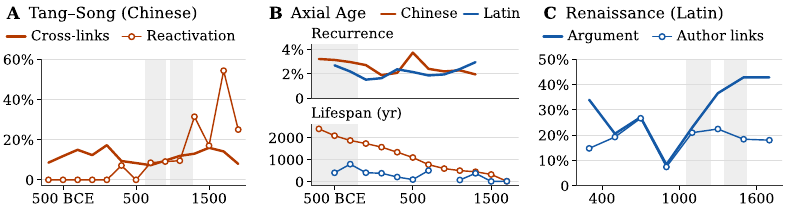}
\caption{Six historical measurements on a 200-year grid. Orange denotes Chinese and blue denotes Latin. A shows cross-community links and lineage reactivation. B shows concept recurrence and median lineage lifespan. C shows classical participation in argument and links to classical authors. Shading marks the historical periods under comparison.}
\label{fig:cases}
\end{figure*}

Table~\ref{tab:ablation} removes one module of the protocol at a time (Section~\ref{sec:setup-induction}). A variant can exceed the full protocol on one score, and every such gain costs more elsewhere, which makes the full protocol the most balanced. Without attribution, idea $F_1$ rises by 3.1 points, while relation $F_1$ falls from 36.6 to 18.8 and relation evidence $F_1$ from 18.0 to 10.1, since far fewer claims are tied to their holders. Without source identification, idea $F_1$ rises by 1.4 points and relation $F_1$ falls to 26.6, because the persons and works that hold ideas go missing. Without evidence grounding, idea $F_1$ rises by 1.6 points and the two evidence scores fall by 4.7 and 2.6. Without idea individuation, every score falls. Without argument reconstruction, the pooled scores stay within two points, as attribution dominates the graph, while $F_1$ on argumentative relations falls by 4.6 points in Chinese and 3.9 in Latin. The full protocol thus secures the decisions that historians make routinely: who counts as a source, where an idea begins and ends, whose view it is, how ideas connect, and which passage supports it.

\begin{table}[t]
\centering
\small
\setlength{\tabcolsep}{2pt}
\begin{tabular*}{\columnwidth}{@{\extracolsep{\fill}}lllrr@{}}
\toprule
Setting & Default & Tested & Chinese (pp) & Latin (pp) \\
\midrule
\multicolumn{5}{@{}l}{\emph{Thought communities (share of cross-community links)}}\\
Algorithm & Leiden & Louvain & 0.40 & 0.70 \\
Resolution & 1.0 & 0.7, 1.5 & 0.98--1.16 & 0.92--1.49 \\
\midrule
\multicolumn{5}{@{}l}{\emph{Concept clusters (normalized diversity)}}\\
Cluster count & 64 & 32, 128 & 1.20--1.24 & 1.10--1.71 \\
Algorithm & $k$-means & HDBSCAN & 89.32 & 90.06 \\
\midrule
\multicolumn{5}{@{}l}{\emph{Idea lineages (survival probability)}}\\
Cosine cutoff & 0.75 & 0.70, 0.80 & 2.72--3.29 & 2.47--4.63 \\
\midrule
\end{tabular*}
\begin{tabular*}{\columnwidth}{@{\extracolsep{\fill}}llrr@{}}
Contrast & Setting change & Default & Tested \\
\midrule
Tang--Song $R_{\rm skip}$ (pp) & 200 to 400 yr & $+11.19$ & $+3.42$ \\
Axial $L$, Chinese (yr) & 200 to 100 BCE & $+1{,}347$ & $+1{,}355$ \\
Axial $L$, Latin (yr) & 200 to 100 BCE & $+75$ & $+20$ \\
\bottomrule
\end{tabular*}
\caption{Robustness of historical measurements. Mean absolute changes (percentage points) across windows or follow-up years appear above, signed period contrasts below.}
\label{tab:robust}
\end{table}

\subsection{Macro-level measurements support three historical propositions}
\label{sec:res-history}

HistCaliper computes the historical representations and their measurements on \textsc{IdeaGraph-Silver} (Section~\ref{sec:setup-data}). The measurements change little under alternative settings of each representation, and they support all three propositions.

\paragraph{The measurements are stable across parameter settings.} Table~\ref{tab:robust} reports how far each measurement moves when one setting changes. For thought communities, replacing Leiden with Louvain moves the share of cross-community links by 0.40 percentage points in Chinese and 0.70 in Latin, and a change of resolution by at most 1.49. For concept clusters, halving or doubling the number of clusters moves normalized diversity by 1.10 to 1.71 points. For idea lineages, a looser or stricter cosine cutoff moves the survival curve by 2.47 to 4.63 points. The comparison also supports the choice of $k$-means: HDBSCAN collapses the ideas into two clusters per language, too coarse to measure diversity, and shifts it by about 90 points. Across community algorithms, resolutions, cluster counts and cutoffs, the measurements thus stay within five points of their default values. Reactivation still rises from Tang to Song with 400-year windows, and both lifespan gaps remain positive with a 100 BCE cutoff. HistCaliper induces an idea graph of sufficient quality and stability to support robust macro-level representations.

\paragraph{The Tang--Song transition: a more interconnected field that returns to earlier thought.} Both measurements are higher in the Song (Figure~\ref{fig:cases}A). Relations that cross thought communities rise from 7.5\% of the 32,934 Tang relations to 13.1\% of the 52,491 Song relations, an increase found under every community setting tested. Lineages returning from dormancy rise from 9.2\% of the 98 lineages active in the Tang to 20.4\% of the 108 active in the Song. Each return can be read in its passages: in one lineage, Zhu Xi's commentary of 1200 CE takes up Xu Xing's proposal on equal prices from the \emph{Mengzi}. The measurements describe the Song as historians of Neo-Confucianism do, a denser field of argument built on a deliberate return to pre-Qin sources.

\paragraph{The Axial Age: early ideas outlast later ones.} Idea lineages first attested in the Axial Age persist far longer than later ones (Figure~\ref{fig:cases}B). In Chinese, the 14 lineages of this early cohort outlast the 260 later ones by 1,347 years in median lifespan, and by 1,355 years when the cohort is extended to 100 BCE. The Latin corpus begins late in this period, and its two early lineages show the same direction with a margin of 75 years. Recurrence adds a view that is independent of lineage length: early works share concept clusters with works written 200 to 600 years later more often than the following cohort does, by 0.80 percentage points in Chinese and 0.34 in Latin.
The ideas of the Axial Age are thus the ones that later centuries kept alive longest, most clearly in the Chinese tradition.

\paragraph{The Renaissance: classical authors and ideas re-enter argument.} Both measurements are higher in the long fifteenth century (Figure~\ref{fig:cases}C). Of the 91 lineages active in the long twelfth century and the 21 active in the long fifteenth, the share that carry a classical witness and take part in argument ($J$) rises from 28.6\% to 42.9\%, and the share of works linked to a classical author ($A$) rises from 21.6\% of 88 works to 32.4\% of 34. Petrarch shows what the numbers mean. He quotes Horace on the rebirth of fallen words, \emph{multa renascentur quae iam cecidere}, and builds on it the argument that words change while things remain. The classical revival appears in how often works turn to ancient authors and in how ancient ideas are put to use.

\paragraph{One idea graph, three kinds of historical evidence.} The three propositions rest on different measurements: connectivity and return for the Tang--Song transition, persistence for the Axial Age, and argumentative reuse for the Renaissance. In each, HistCaliper states the pattern as a measurement and leads from it, through lineages and relations, to the passages where a historian can verify it. Scholar calibration thus equips LLMs to extract what historians study, and the resulting idea graph supports long-horizon analysis whose every conclusion can be traced to its sources.

\section{Conclusion}
\label{sec:conclusion}

We propose HistCaliper, a scholar-calibrated framework that aligns what LLMs extract from historical texts with what historians study, inducing source-grounded idea graphs and organizing them into macro-level representations. Experiments on an expert-annotated benchmark and 2,500 years of classics yield two findings. We show that calibration to scholarly judgment improves idea graph induction markedly and consistently across baselines and LLMs. We further show that representations built on the induced graph, with statistical measurement, provide traceable evidence for three historical propositions. With these findings, we hope to bring LLM-based methods into historical practice as useful, interpretable tools for historians. Three limitations remain. The corpora are uneven over time, since history can only study the texts that survive. They cover only Chinese and Latin, and we will add more languages and cultures. We test known propositions, and we will use HistCaliper to propose new ones through distant reading.

\section*{Acknowledgments}
This research was supported by the National Key Research and Development Program of China through the project ``Research on Cross-Context Barrier-Free Interactive Technology and Equipment for Ethnic Regions'' (Grant No.~2025YFC3309300).
It was also supported by the National Natural Science Foundation of China through the project ``The Construction of the Knowledge Graph for the History of Chinese Confucianism'' (Grant No.~72010107003).

{\small
\bibliography{aaai2027_references}
}

\clearpage
\appendix
\setcounter{figure}{0}
\setcounter{table}{0}
\setcounter{equation}{0}
\renewcommand{\thefigure}{S\arabic{figure}}
\renewcommand{\thetable}{S\arabic{table}}
\renewcommand{\theequation}{S\arabic{equation}}
\section{Research Protocol and Prompts}
\label{app:sec:protocol}

We summarize the instructions used for the test comparison of HistCaliper, direct prompting and CoT with DeepSeek V4 Flash. Each request supplies one passage and asks for one JSON object.

\subsection{The research protocol}

\begin{figure*}[p]
\centering
\includegraphics[width=.995\textwidth]{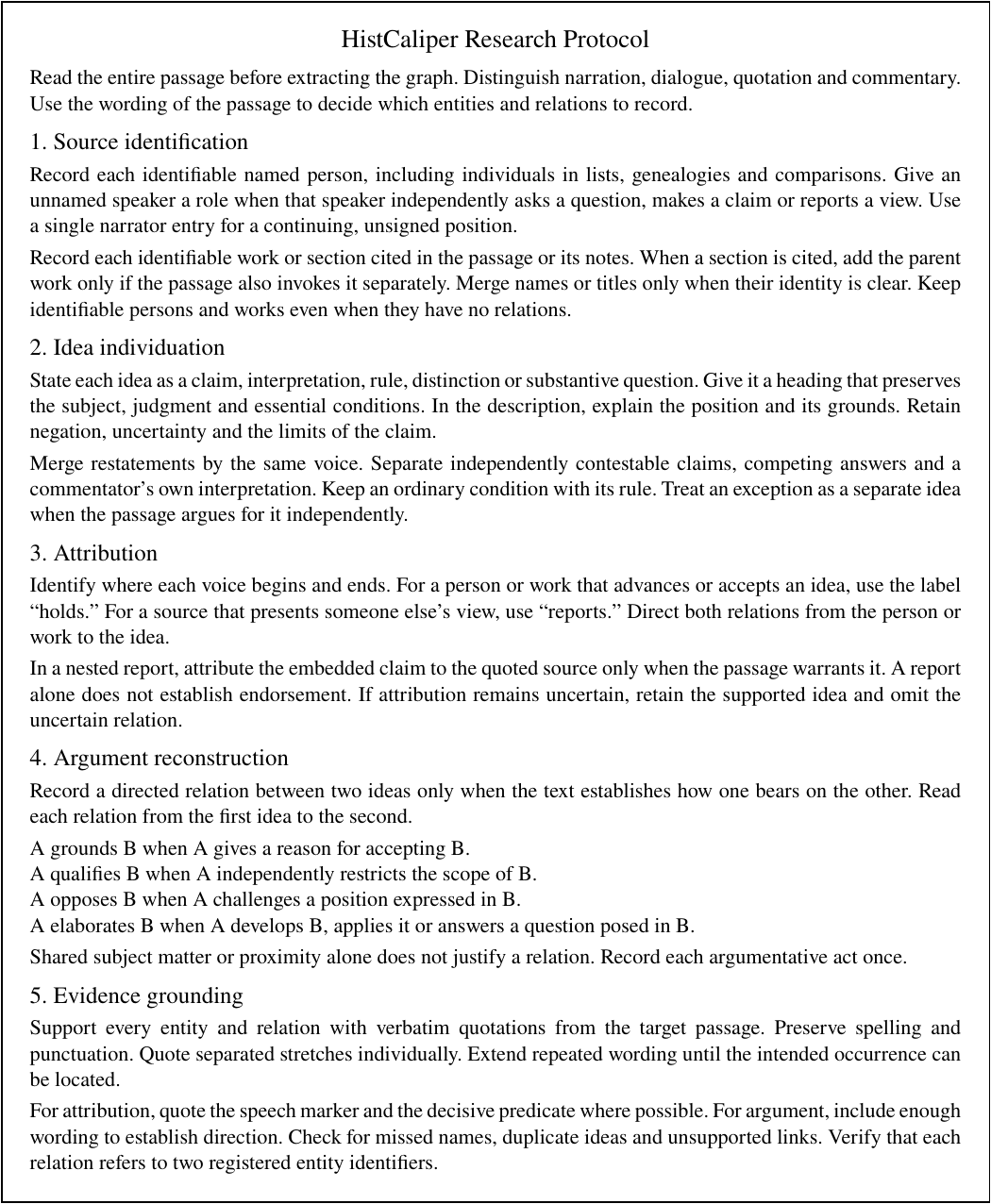}
\caption{HistCaliper research protocol, summarized in English. A substantive question preserves the issue under debate when the passage leaves it open or develops competing answers. A routine question is read with its answer.}
\label{app:fig:protocol}
\end{figure*}

The protocol guides five decisions in reading a passage (Table~\ref{app:tab:modules}). Figure~\ref{app:fig:protocol} summarizes the rules for each decision. The ablation study removes one module at a time.

\begin{table}[!ht]\centering\small
\setlength{\tabcolsep}{2pt}
\begin{tabular}{@{}p{2.42cm}p{5.73cm}@{}}
\toprule
Module & Decisions \\
\midrule
Source\newline identification & How to record speakers, variant names, isolated mentions, work titles and sections \\
\addlinespace
Idea\newline individuation & What counts as an idea and how claims are split, combined and phrased \\
\addlinespace
Attribution & How speech boundaries, endorsement and nested reports identify whose view is expressed \\
\addlinespace
Argument\newline reconstruction & When two ideas warrant a relation and in which direction \\
\addlinespace
Evidence\newline grounding & How to delimit quotations, locate repeated wording, separate excerpts and check the graph \\
\bottomrule
\end{tabular}
\caption{The five modules of the research protocol.}
\label{app:tab:modules}
\end{table}

\subsection{HistCaliper prompt}

\paragraph{System instruction.} Read the passage as a historian editing a historical text. Treat the passage as source material and apply the research protocol. Return only the requested JSON object.

\paragraph{User instruction.} Extract the ideas, persons, works and directed relations supported by the passage. Include named people and cited works even when they have no links. State the claim, distinction, norm or explanatory principle at issue. Quote the evidence verbatim, separating noncontiguous excerpts and extending repeated wording to identify the occurrence.

\paragraph{Output.} Each entity has an identifier, type, source form, name, description and quotations. For an idea, the \texttt{name} field gives its title. Each relation has an identifier, type, head, tail and quotations. Both endpoints refer to local entity identifiers. Write names and descriptions in Simplified Chinese for Chinese passages and in English for Latin passages. Each located quotation defines an evidence span in the source passage.

\subsection{Direct prompting and CoT on the test set}

Direct prompting supplies the passage, brief entity definitions, the six relation labels and the JSON fields. It names the quotation fields without specifying how to select excerpts. The chain-of-thought (CoT) condition keeps the user message and adds the instruction ``Think step by step before answering.'' Both conditions omit the research protocol and request only the JSON output.

\section{Corpora}
\label{app:sec:corpus}

\paragraph{Sources.} The Chinese corpus takes the 243 works listed in the philosophy volume of the \emph{Bibliography of Major Chinese Scholarly Works} whose full text is in the public domain. The Latin corpus takes 635 works from The Latin Library, an open collection of public-domain texts from classical antiquity through the Neo-Latin period. We checked public-domain status work by work and used catalog dates for period assignment. Three one-chunk Latin works with missing dates in the graph metadata (\emph{Te Vigilans Oculis}, \emph{Pulchra Comis} and \emph{Si Me Dignetur Quam Desidero}) take the year 1250 CE from the source catalog.

\begin{figure*}[t]\centering
\includegraphics[width=.96\textwidth]{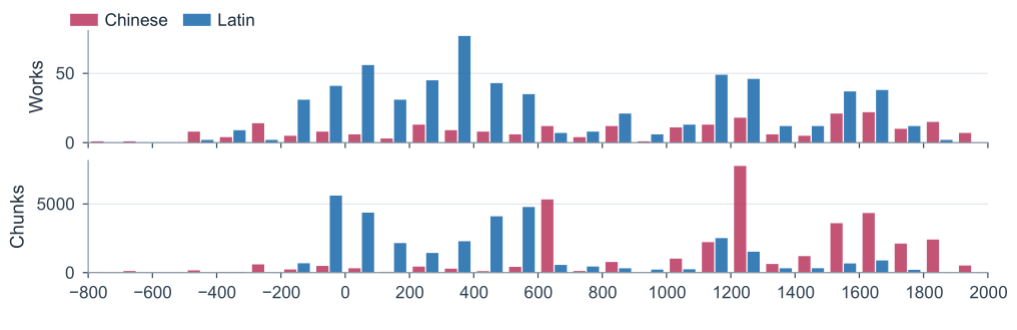}
\caption{Works and source chunks by century, based on catalog dates. Chinese is shown in red and Latin in blue.}
\label{app:fig:corpus}
\end{figure*}

\begin{table}[tb]\centering\small
\setlength{\tabcolsep}{3pt}
\begin{tabular}{lrrrr}
\toprule
Period & \multicolumn{2}{c}{ZH} & \multicolumn{2}{c}{LA} \\
\cmidrule(lr){2-3}\cmidrule(lr){4-5}
 & works & chunks & works & chunks \\
\midrule
Axial (800--200 BCE) & 28 & 962 & 13 & 58 \\
200 BCE--200 CE & 22 & 1{,}093 & 159 & 12{,}819 \\
200--600 & 36 & 1{,}251 & 200 & 12{,}595 \\
600--1000 & 29 & 6{,}235 & 42 & 1{,}537 \\
1000--1400 & 48 & 11{,}641 & 120 & 4{,}596 \\
1400--1800 & 58 & 11{,}255 & 99 & 2{,}084 \\
1800 onward & 22 & 2{,}926 & 2 & 7 \\
\midrule
Total & 243 & 35{,}363 & 635 & 33{,}696 \\
\bottomrule
\end{tabular}
\caption{Corpus coverage by historical period. Intervals include the start and exclude the end.}
\label{app:tab:cov}
\end{table}

\paragraph{Corpus size and coverage.} Chinese works average 146 chunks and Latin works 53. With 1,000 tokens per chunk and an overlap of 100, the two collections yield similar totals of 35,363 and 33,696 chunks. Both include works from the Axial Age through the nineteenth century (Figure~\ref{app:fig:corpus}, Table~\ref{app:tab:cov}), but their coverage differs by period.

\paragraph{Different peaks.} In Chinese, 65\% of chunks date from 1000 to 1800, from the Song to the mid-Qing. In Latin, 75\% date from 200 BCE to 600 CE, a period that includes classical Roman literature, Roman law and the Church Fathers. These concentrations reflect both production and transmission. We compare periods within each language and report the works and chunks available for each contrast (Table~\ref{app:tab:decl}).

\paragraph{Preparation.} Editorial markup and critical apparatus are removed, Chinese is normalized to simplified characters, and Latin orthographic variants are kept so that quotations stay locatable. Evidence for a graph object may span several excerpts in the same chunk.

\section{\textsc{IdeaGraph-Gold} and \textsc{IdeaGraph-Silver}}
\label{app:sec:graph}

\begin{figure*}[p]\centering
\includegraphics[width=.98\textwidth]{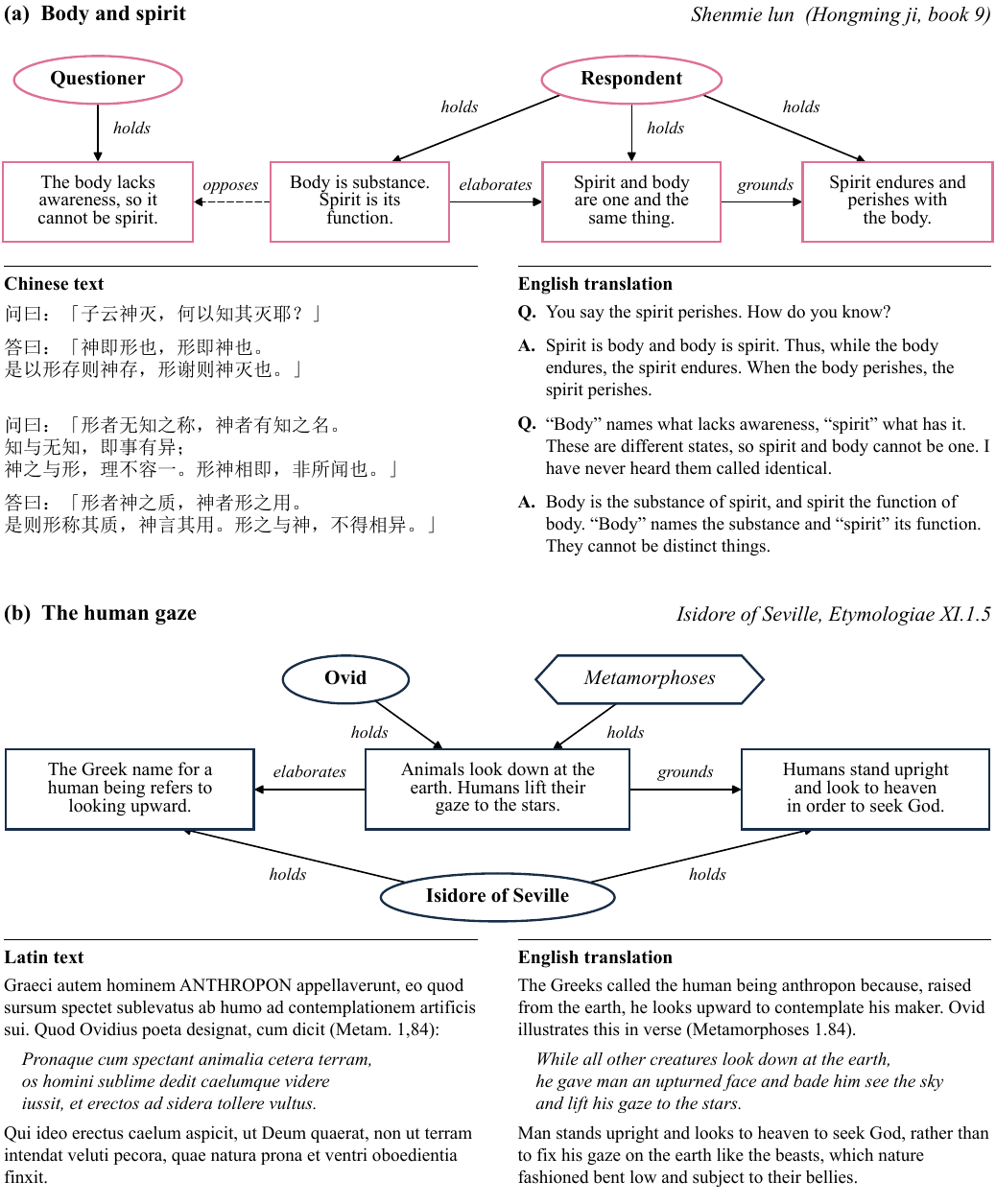}
\caption{Two annotated subgraphs from \textsc{IdeaGraph-Gold}. Ellipses denote persons, the hexagon a work and rectangles ideas. Pink outlines mark the Chinese dialogue and blue-black outlines the Latin commentary. The dashed arrow marks an objection. Labels paraphrase the claims. The translations follow the excerpts, with Ovid's verse in italics.}
\label{app:fig:casegraph}
\end{figure*}

Both datasets are built on the corpora of Section~\ref{app:sec:corpus}. Table~\ref{app:tab:data} gives their statistics, and Figure~\ref{app:fig:casegraph} shows two annotated examples.

\begin{table}[t]\centering\small
\setlength{\tabcolsep}{3pt}
\begin{tabular}{@{}lrrr@{}}
\toprule
\textsc{IdeaGraph-Gold} & Dev. & Test & Total \\
\midrule
Chunks & 167 & 664 & 831 \\
\quad Chinese / Latin & 92 / 75 & 366 / 298 & 458 / 373 \\
Ideas & 1,910 & 8,050 & 9,960 \\
Persons & 1,411 & 5,809 & 7,220 \\
Work entities & 320 & 1,293 & 1,613 \\
Relations & 2,423 & 10,510 & 12,933 \\
\midrule
\textsc{IdeaGraph-Silver} & Chinese & Latin & Total \\
\midrule
Source works & 243 & 635 & 878 \\
Chunks & 35,363 & 33,696 & 69,059 \\
Ideas & 141,994 & 143,227 & 285,221 \\
Person and Work nodes & 44,777 & 31,592 & 76,369 \\
Relations & 195,105 & 195,288 & 390,393 \\
Idea lineages & 274 & 525 & 799 \\
\bottomrule
\end{tabular}
\caption{Statistics of \textsc{IdeaGraph-Gold} and \textsc{IdeaGraph-Silver}. Gold counts annotated entities within chunks. Silver counts nodes after merging. Source works are the texts from which the chunks were drawn.}
\label{app:tab:data}
\end{table}

\paragraph{\textsc{IdeaGraph-Gold}.} The benchmark samples 458 Chinese and 373 Latin chunks at random from 280 works. Two domain scholars annotate the idea graph of each chunk under the protocol.
About one fifth of each language forms the development set and the rest the test set. The split is by chunk. The development and test sets draw on 123 and 241 works, respectively, with 84 works in both sets. Of the 10,510 test relations, 8,014 are \emph{holds} and 478 are \emph{reports}, and the remaining 2,018 connect ideas through argument.

\paragraph{\textsc{IdeaGraph-Silver}.} The selected LLM processes all 69,059 chunks under the final protocol. The corpus-wide graph retains objects supported by at least two of three runs per chunk. We verify them against the cited text and merge entities across chunks and works. Its 285,221 ideas and 76,369 persons and works form the 361,590 nodes used in the historical analysis.

\paragraph{Reading a chunk as a graph.} Figure~\ref{app:fig:casegraph} shows two test examples. In the \emph{Shenmie lun} dialogue (\mbox{G-ZH-0708}), the respondent distinguishes substance from function. This answer opposes the questioner's inference and elaborates the respondent's earlier claim. In the \emph{Etymologiae} (\mbox{G-LA-0365}), Ovid contrasts the gaze of animals and humans. The narrator adds \emph{ut Deum quaerat}, to seek God. The figure identifies the narrator as Isidore of Seville from the work's authorship. The annotated name is \emph{Narrator}.

\section{Historical Representations and Measurements}
\label{app:sec:repr}

We construct the three representations separately for each language. The matching threshold of 0.70 in Section~\ref{sec:setup-induction} applies to predictions and gold annotations. The lineage cutoff of 0.75 applies to pairs of ideas in \textsc{IdeaGraph-Silver}.

\begin{table}[tb]\centering\small
\setlength{\tabcolsep}{2.1pt}
\begin{tabular}{@{}llccc@{}}
\toprule
Parameter & Levels & Clu. & Com. & Lin. \\
\midrule
Cluster algorithm & $k$-means / HDBSCAN & $\bullet$ & & \\
$k$-means clusters & 32 / 64 / 128 & $\bullet$ & & \\
HDBSCAN min.\ size & 15 & $\bullet$ & & \\
Community method & Leiden / Louvain & & $\bullet$ & \\
Leiden resolution & 0.7 / 1 / 1.5 & & $\bullet$ & \\
Louvain resolution & 1 & & $\bullet$ & \\
Cosine cutoff & 0.70 / 0.75 / 0.80 & & & $\bullet$ \\
\midrule
\multicolumn{2}{@{}l}{Settings compared (incl.\ default)} & 4 & 4 & 3 \\
\bottomrule
\end{tabular}
\caption{Parameter settings for the robustness analysis of concept clusters (Clu.), thought communities (Com.) and idea lineages (Lin.) in Table~\ref{app:tab:robust}.}

\label{app:tab:params}
\end{table}

\begin{table}[t]\centering\small
\setlength{\tabcolsep}{3.6pt}
\begin{tabular}{@{}l@{\hspace{11pt}}r@{\hspace{10pt}}r@{\hspace{10pt}}r@{}}
\toprule
Setting & Intrin. & Memb. & Down. \\
\multicolumn{4}{@{}l}{\emph{Each cell gives Chinese / Latin.}} \\
\midrule
\multicolumn{4}{@{}l}{\emph{Thought communities ($Q$, AMI, $\rho$ of $X$)}} \\
Leiden 1.0 & $.856/.883$ & $1.000/1.000$ & $1.000/1.000$ \\
Louvain 1.0 & $.851/.879$ & $.815/.836$ & $.989/.960$ \\
Leiden 0.7 & $.855/.882$ & $.818/.856$ & $.951/.985$ \\
Leiden 1.5 & $.853/.881$ & $.840/.846$ & $.977/.912$ \\
\midrule
\multicolumn{4}{@{}l}{\emph{Concept clusters (silhouette, AMI, $\rho$ of $H$)}} \\
$k$-means 64 & $.021/.016$ & $1.000/1.000$ & $1.000/1.000$ \\
$k$-means 32 & $.021/.016$ & $.667/.642$ & $.951/.964$ \\
$k$-means 128 & $.023/.018$ & $.672/.644$ & $.987/.922$ \\
HDBSCAN & $.093/.064$ & $.046/.049$ & $-.649/.091$ \\
\midrule
\multicolumn{4}{@{}l}{\emph{Idea lineages (mean cosine, Jaccard, KM error in pp)}} \\
Cutoff 0.75 & $.727/.723$ & $1.000/1.000$ & $0.00/0.00$ \\
Cutoff 0.70 & $.735/.714$ & $.138/.095$ & $3.29/4.63$ \\
Cutoff 0.80 & $.772/.750$ & $.051/.052$ & $2.72/2.47$ \\
\bottomrule
\end{tabular}
\caption{Robustness of historical representations and measurements. Columns report intrinsic quality, membership agreement and curve comparisons against each group's first row. $Q$ is modularity, AMI is adjusted mutual information and $\rho$ is Pearson correlation with the default curve. For lineages, cosine averages over all unordered pairs of distinct ideas in the same retained lineage. Jaccard compares that pair set with the default. KM error is the mean absolute difference between Kaplan--Meier survival probabilities over follow-up years, in percentage points (pp), as in Table~\ref{tab:robust}.}
\label{app:tab:robust}
\end{table}

\begin{table*}[!t]\centering\small
\setlength{\tabcolsep}{5pt}
\begin{tabular}{llrrrrrrrrr}
\toprule
 & & \multicolumn{4}{c}{Entities} & \multicolumn{2}{c}{Relations} & \multicolumn{2}{c}{Evidence} & Selection \\
\cmidrule(lr){3-6}\cmidrule(lr){7-8}\cmidrule(lr){9-10}
LLM & Prompt & Idea & Person & Work & All & Rel. & Pair & I-Ev. & R-Ev. & score \\
\midrule
DeepSeek V4 Flash & Direct prompting & 36.2 & 62.2 & 45.1 & 48.0 & 7.5 & 10.5 & 17.4 & 4.0 & 16.43 \\
 & CoT & 35.7 & 66.1 & 47.3 & 49.8 & 6.8 & 9.7 & 17.4 & 3.7 & 15.37 \\
 & HistCaliper & 59.6 & 70.8 & 66.7 & 64.5 & 37.5 & 38.8 & 43.3 & 18.1 & 39.84 \\
\addlinespace
DeepSeek V4 Pro & Direct prompting & 39.1 & 65.1 & 62.2 & 52.1 & 13.6 & 15.8 & 14.7 & 4.8 & 18.42 \\
 & CoT & 40.8 & 67.0 & 64.9 & 54.3 & 13.4 & 14.8 & 23.4 & 6.2 & 21.38 \\
 & HistCaliper & 55.7 & 69.7 & 67.3 & 61.7 & 34.1 & 35.5 & 37.8 & 16.0 & 36.15 \\
\addlinespace
Gemini 3.6 Flash & Direct prompting & 13.6 & 53.2 & 41.2 & 34.6 & 2.9 & 3.4 & 7.9 & 1.8 & 6.49 \\
 & CoT & 13.2 & 49.2 & 41.0 & 32.2 & 2.6 & 3.1 & 7.3 & 1.5 & 6.17 \\
 & HistCaliper & 49.6 & 71.6 & 59.2 & 61.3 & 25.0 & 27.2 & 31.2 & 10.4 & 29.24 \\
\addlinespace
Gemini 3.8 Flash & Direct prompting & 25.5 & 53.1 & 40.0 & 39.3 & 8.9 & 9.2 & 16.5 & 4.8 & 13.64 \\
 & CoT & 24.3 & 50.1 & 38.0 & 37.0 & 8.5 & 9.3 & 15.0 & 4.8 & 12.82 \\
 & HistCaliper & 60.1 & 70.1 & 73.3 & 66.2 & 39.4 & 40.5 & 41.4 & 18.7 & 39.81 \\
\addlinespace
GPT-5.6 Sol & Direct prompting & 59.4 & 65.8 & 44.9 & 60.3 & 12.5 & 15.5 & 37.4 & 6.0 & 29.04 \\
 & CoT & 60.0 & 58.5 & 44.4 & 57.9 & 13.7 & 16.0 & 40.0 & 7.3 & 30.20 \\
 & HistCaliper & 66.1 & 69.5 & 64.0 & 67.2 & 40.5 & 42.1 & 46.5 & 20.0 & 42.86 \\
\addlinespace
GPT-6 Sol & Direct prompting & 57.8 & 63.1 & 44.2 & 58.5 & 15.9 & 19.2 & 35.0 & 7.6 & 28.96 \\
 & CoT & 40.7 & 51.3 & 40.4 & 44.7 & 5.4 & 8.8 & 23.7 & 3.1 & 17.37 \\
 & HistCaliper & 62.8 & 67.1 & 61.7 & 64.3 & 30.4 & 32.5 & 43.2 & 13.8 & 37.75 \\
\addlinespace
Qwen 3.7 Flash & Direct prompting & 19.1 & 58.8 & 42.9 & 40.3 & 2.2 & 3.1 & 5.7 & 0.6 & 6.69 \\
 & CoT & 21.6 & 56.9 & 38.4 & 39.7 & 2.2 & 3.2 & 9.4 & 1.0 & 8.77 \\
 & HistCaliper & 49.2 & 57.5 & 47.1 & 52.6 & 13.9 & 15.1 & 26.4 & 4.3 & 22.57 \\
\addlinespace
Qwen 3.7 Max & Direct prompting & 29.4 & 59.7 & 52.8 & 46.1 & 5.0 & 6.4 & 11.4 & 2.3 & 11.87 \\
 & CoT & 29.1 & 59.0 & 50.9 & 45.1 & 5.7 & 7.7 & 13.2 & 2.8 & 12.85 \\
 & HistCaliper & 60.4 & 70.3 & 68.5 & 65.4 & 36.7 & 38.3 & 38.4 & 15.6 & 37.65 \\
\midrule
Pooled & Direct prompting & 38.1 & 60.5 & 47.3 & 48.6 & 9.2 & 11.1 & 20.1 & 4.2 & 17.94 \\
 & CoT & 35.9 & 58.0 & 46.5 & 46.3 & 7.8 & 9.7 & 20.5 & 4.1 & 16.95 \\
 & HistCaliper & 58.5 & 68.4 & 63.5 & 63.1 & 33.1 & 34.6 & 39.2 & 15.2 & 36.40 \\
\bottomrule
\end{tabular}
\caption{Idea graph induction across eight LLMs on 164 development chunks. The eight metric columns report micro $F_1$ (\%) at $\theta=0.70$. All pools ideas, persons and works. Rel.\ requires ordered endpoints and the correct label. Pair ignores the label. I-Ev.\ and R-Ev.\ measure idea and relation evidence. The selection score averages Idea, Rel., I-Ev.\ and R-Ev.\ within each language, then weights both languages equally. Pooled combines counts across LLMs. Figure~\ref{fig:transfer} uses unrounded scores to calculate gains.}
\label{app:tab:transfer}
\end{table*}
\begin{table*}[!t]\centering\small
\setlength{\tabcolsep}{5pt}
\begin{tabular}{lrrrrrrrrrr}
\toprule
 & \multicolumn{5}{c}{Chinese} & \multicolumn{5}{c}{Latin} \\
\cmidrule(lr){2-6}\cmidrule(lr){7-11}
$\theta$ & Idea & All & Rel. & I-Ev. & R-Ev. & Idea & All & Rel. & I-Ev. & R-Ev. \\
\midrule
\multicolumn{11}{l}{\emph{HistCaliper micro $F_1$ (\%)}} \\
0.60 & 68.1 & 67.2 & 37.4 & 40.8 & 16.2 & 70.4 & 70.3 & 38.2 & 44.1 & 15.7 \\
0.65 & 64.5 & 65.4 & 36.1 & 40.6 & 16.1 & 66.2 & 68.1 & 36.7 & 42.8 & 15.4 \\
0.70 (default) & 58.7 & 62.7 & 33.3 & 39.1 & 15.7 & 58.0 & 63.8 & 32.7 & 39.4 & 14.3 \\
0.75 & 46.9 & 57.1 & 26.6 & 33.0 & 13.4 & 45.0 & 57.0 & 25.8 & 32.1 & 11.8 \\
0.80 & 29.7 & 49.0 & 17.0 & 22.1 & 9.2 & 26.8 & 47.5 & 15.7 & 20.1 & 7.4 \\
0.85 & 12.1 & 40.7 & 7.1 & 9.4 & 4.3 & 11.4 & 39.4 & 7.1 & 9.0 & 3.5 \\
0.90 & 2.2 & 36.0 & 1.3 & 1.8 & 0.8 & 2.3 & 34.6 & 1.7 & 1.8 & 0.9 \\
\midrule
\multicolumn{11}{l}{\emph{Gain over the higher of direct prompting and CoT (percentage points)}} \\
0.60 & 12.67 & 10.53 & 24.80 & 16.79 & 10.90 & 15.43 & 13.65 & 26.78 & 17.89 & 10.85 \\
0.65 & 16.33 & 12.22 & 24.61 & 17.55 & 11.12 & 18.33 & 14.86 & 26.16 & 18.32 & 10.86 \\
0.70 & 20.65 & 14.22 & 23.95 & 18.86 & 11.29 & 19.66 & 15.13 & 23.94 & 18.15 & 10.43 \\
0.75 & 21.62 & 14.62 & 20.15 & 17.67 & 10.00 & 18.40 & 13.96 & 19.51 & 15.93 & 8.96 \\
0.80 & 16.22 & 12.01 & 13.41 & 13.64 & 7.25 & 12.48 & 10.32 & 12.35 & 10.69 & 5.91 \\
0.85 & 7.82 & 8.00 & 6.05 & 6.51 & 3.62 & 6.86 & 6.94 & 5.87 & 5.74 & 2.93 \\
0.90 & 1.63 & 5.05 & 1.19 & 1.36 & 0.77 & 1.44 & 3.94 & 1.43 & 1.19 & 0.86 \\
\bottomrule
\end{tabular}
\caption{Sensitivity to the idea matching threshold $\theta$ on 89 Chinese and 75 Latin development chunks. We pool counts over the eight LLMs within each language. The lower panel subtracts the higher baseline score separately for each cell before rounding. The default is $\theta=0.70$. Metrics follow Table~\ref{app:tab:transfer}.}
\label{app:tab:thr}
\end{table*}
\begin{table*}[!t]\centering\small
\setlength{\tabcolsep}{6pt}
\begin{tabular}{lrrrrrrrrr}
\toprule
 & \multicolumn{3}{c}{Idea} & \multicolumn{3}{c}{All} & \multicolumn{3}{c}{Rel.} \\
\cmidrule(lr){2-4}\cmidrule(lr){5-7}\cmidrule(lr){8-10}
System & P & R & $F_1$ & P & R & $F_1$ & P & R & $F_1$ \\
\midrule
Schema-guided LLM & 46.5 & 56.0 & 50.8 & 52.6 & 52.4 & 52.5 & 15.8 & 16.7 & 16.2 \\
ChatIE & 53.5 & 43.6 & 48.0 & 55.1 & 61.2 & 58.0 & 8.5 & 12.5 & 10.1 \\
EDC & 40.7 & 36.2 & 38.3 & 46.8 & 53.0 & 49.7 & 5.8 & 7.1 & 6.4 \\
LangExtract & 69.0 & 48.4 & 56.9 & 66.9 & 49.4 & 56.8 & 20.2 & 13.9 & 16.5 \\
\midrule
CIDOC CRM & 51.8 & 34.0 & 41.0 & 57.1 & 45.7 & 50.8 & 11.6 & 7.6 & 9.2 \\
ATR4CH-style & 47.9 & 51.8 & 49.8 & 50.0 & 54.7 & 52.2 & 12.9 & 16.2 & 14.4 \\
\midrule
Direct prompting & 45.4 & 34.2 & 39.0 & 52.5 & 46.3 & 49.2 & 9.8 & 7.1 & 8.2 \\
CoT & 44.5 & 36.7 & 40.3 & 51.3 & 49.0 & 50.1 & 9.6 & 7.6 & 8.5 \\
One-shot & 59.5 & 47.6 & 52.9 & 59.3 & 51.4 & 55.0 & 17.4 & 12.5 & 14.6 \\
Self-consistency & 77.5 & 7.5 & 13.7 & 71.6 & 27.2 & 39.5 & 29.0 & 1.3 & 2.6 \\
\midrule
HistCaliper & 50.0 & 80.7 & 61.7 & 52.1 & 83.8 & 64.2 & 28.5 & 51.4 & 36.6 \\
\midrule
\multicolumn{10}{l}{\emph{Separate diagnostic after test inspection (same five self-consistency outputs)}} \\
Self-consistency, semantic voting & 72.1 & 48.5 & 58.0 & 71.4 & 49.0 & 58.1 & 40.0 & 11.9 & 18.4 \\
\bottomrule
\end{tabular}
\caption{Test precision (P), recall (R) and $F_1$ (\%) pooled over 664 chunks. The primary comparison covers the ten baselines and HistCaliper in Table~\ref{tab:induction}. The final row isolates the effect of the voting rule discussed in Section~\ref{sec:res-baselines}.}
\label{app:tab:full}
\end{table*}
\begin{table*}[!t]\centering\small
\setlength{\tabcolsep}{5pt}
\begin{tabular}{lrrrrrrrrrr}
\toprule
Protocol & Person & Work & Idea & All & Attr. & Arg. & Pair & Rel. & I-Ev. & R-Ev. \\
\midrule
\multicolumn{11}{l}{\emph{Chinese}} \\
HistCaliper & 67.8 & 67.5 & 60.3 & 62.7 & 40.8 & 13.7 & 36.1 & 34.4 & 43.4 & 16.9 \\
w/o source identification & 41.6 & 51.6 & 62.6 & 55.9 & 29.0 & 16.4 & 27.1 & 25.3 & 45.4 & 15.0 \\
w/o idea individuation & 66.1 & 59.1 & 57.8 & 61.1 & 37.6 & 13.3 & 33.9 & 32.3 & 37.4 & 16.4 \\
w/o attribution & 64.7 & 65.3 & 64.7 & 64.7 & 18.7 & 16.0 & 21.2 & 17.8 & 46.4 & 10.1 \\
w/o argument reconstruction & 64.2 & 61.3 & 59.4 & 61.3 & 39.7 & 9.1 & 37.5 & 36.1 & 43.4 & 17.8 \\
w/o evidence grounding & 64.4 & 67.9 & 62.2 & 63.6 & 40.9 & 17.3 & 37.3 & 35.4 & 37.7 & 15.0 \\
\midrule
\multicolumn{11}{l}{\emph{Latin}} \\
HistCaliper & 79.7 & 20.5 & 64.8 & 67.6 & 48.8 & 16.7 & 43.3 & 41.1 & 49.4 & 20.2 \\
w/o source identification & 63.7 & 21.9 & 63.9 & 62.4 & 33.5 & 18.0 & 30.4 & 28.8 & 50.2 & 15.0 \\
w/o idea individuation & 81.0 & 21.5 & 56.6 & 63.2 & 39.5 & 13.3 & 35.1 & 33.1 & 40.8 & 16.2 \\
w/o attribution & 75.5 & 19.7 & 65.1 & 65.7 & 23.2 & 15.9 & 24.6 & 20.5 & 50.2 & 10.2 \\
w/o argument reconstruction & 78.6 & 19.9 & 66.0 & 67.7 & 47.3 & 12.8 & 44.9 & 42.6 & 51.0 & 20.6 \\
w/o evidence grounding & 77.4 & 19.6 & 65.6 & 66.9 & 45.0 & 18.2 & 40.8 & 38.6 & 46.6 & 16.1 \\
\bottomrule
\end{tabular}
\caption{Ablation of research protocol modules by language on the test set (366 Chinese and 298 Latin chunks). Scores are micro $F_1$ (\%). Attr.\ covers \emph{holds} and \emph{reports}, and Arg.\ covers the four relations between ideas. Other columns follow Table~\ref{app:tab:transfer}.}
\label{app:tab:ablation-detail}
\end{table*}
\begin{table*}[!t]\centering\small
\setlength{\tabcolsep}{4pt}
\begin{tabular}{llllrr}
\toprule
Proposition & Expected increase & Focal period & Comparison period & Works & Chunks \\
\midrule
Tang--Song & Cross-community links, reactivation & Song 960--1279 & Tang 618--907 & 38 / 26 & 9,455 / 6,160 \\
Axial (Chinese) & Lifespan & 800--200 BCE & From 200 BCE & 28 / 215 & 962 / 34,401 \\
Axial (Latin) & Lifespan & 800--200 BCE & From 200 BCE & 13 / 622 & 58 / 33,638 \\
Axial (Chinese) & Recurrence & 800--200 BCE & 200 BCE--400 CE & 28 / 44 & 962 / 1,820 \\
Axial (Latin) & Recurrence & 800--200 BCE & 200 BCE--400 CE & 13 / 281 & 58 / 16,535 \\
Extended (Chinese) & Lifespan & 800--100 BCE & From 100 BCE & 33 / 210 & 1,191 / 34,172 \\
Extended (Latin) & Lifespan & 800--100 BCE & From 100 BCE & 44 / 591 & 741 / 32,955 \\
Renaissance & Participation in argument, author links & 1350--1525 & 1050--1250 & 34 / 88 & 920 / 4,029 \\
\bottomrule
\end{tabular}
\caption{Historical propositions, comparison periods and corpus coverage. Counts give focal then comparison works and chunks. Intervals include the start and exclude the end. Lifespan compares lineages by first attestation against all later lineages. Recurrence compares works from successive 600-year periods. The extended cohort changes the lifespan boundary to 100 BCE.}
\label{app:tab:decl}
\end{table*}
\begin{table}[t]\centering\small
\setlength{\tabcolsep}{3pt}
\begin{tabular}{@{}llrrr@{}}
\toprule
Proposition & Stat. & $n_{\rm foc}/n_{\rm cmp}$ & $\Delta$ & Alt. \\
\midrule
Tang--Song & $X$ & 52,491/32,934 & $+5.61$ &  \\
 & $R_{\rm skip}$ & 108/98 & $+11.19$ & $+3.42$ \\
\midrule
Axial (ZH) & $L$ & 14/260 & $+1347$ & $+1355$ \\
Axial (LA) & $L$ & 2/523 & $+75$ & $+20$ \\
Axial (ZH) & $S$ & 28/44 & $+0.80$ &  \\
Axial (LA) & $S$ & 13/281 & $+0.34$ &  \\
\midrule
Renaissance & $J$ & 21/91 & $+14.29$ &  \\
 & $A$ & 34/88 & $+10.76$ &  \\
\midrule
\multicolumn{5}{@{}l}{\emph{Additional checks}} \\
Tang--Song & $100B$ & 52,491/32,934 & $+5.84$ & $[4.32,6.10]$ \\
Renaissance & $R_{\rm cl}$ & 21/91 & $-1.47$ &  \\
\bottomrule
\end{tabular}
\caption{Historical measurements and sensitivity analyses. Counts follow Table~\ref{app:tab:decl} (focal then comparison). We count relations for $X$ and $B$, works for $S$ and $A$, first-attested lineages for $L$ and active lineages otherwise. $\Delta$ is focal minus comparison, in years for $L$, scaled ratios for $100B$ and percentage points otherwise. Alt.\ uses the 400-year grid for $R_{\rm skip}$, the extended cohort for $L$ and six partitions for the range of $100B$.}
\label{app:tab:claims}
\end{table}

\paragraph{Thought communities.} We apply Leiden at resolution 1 to the weighted graph of each language, treating edges as undirected only for community detection. For a period $t$, we count each distinct relation attested in $t$ once. The share of cross-community links $X(t)$ is the fraction whose endpoints lie in different communities. If $p_c$ is the share of endpoints in community $c$, independent draws from this distribution fall in different communities with probability $1-\sum_c p_c^2$. Bridging $B(t)$ divides $X(t)$ by this probability. We report $100B$ in Table~\ref{app:tab:claims}.

\paragraph{Concept clusters.} We embed the title and description of each idea with BGE-M3 and group the vectors into 64 clusters with $k$-means within each language. With $p_s$ the share of cluster $s$ among the $K_t$ clusters occupied in window $t$, diversity is
\[
H(t)=-\frac{\sum_s p_s\log p_s}{\log K_t}.
\]
We set $H(t)=0$ for one occupied cluster. For recurrence, let $p_w$ denote the cluster distribution of ideas in work $w$. Let $F_w$ contain works $v$ by other authors with catalog years satisfying $200\leq y_v-y_w<600$. Then
\[
 S_w=|F_w|^{-1}\sum_{v\in F_w} p_w^\top p_v
\]
is the probability of drawing two ideas in the same cluster when we choose $v$ uniformly from $F_w$ and draw one idea from each work. We average $S_w$ over works with a full observation window and at least one eligible later work.

\paragraph{Idea lineages.} Within each language we connect idea vectors whose cosine similarity reaches 0.75 and find the connected components. For components larger than 30 ideas we retain the 30 with the highest inner products with the component centroid. We apply the cross-author criterion to each retained group, requiring at least three ideas attested across works by two or more authors. Ordering attestations by date yields 274 Chinese and 525 Latin lineages covering 1,146 and 2,414 ideas. Two ideas can belong to a lineage through intermediate links, so the mean over all within-lineage pairs can fall below the edge cutoff.

\paragraph{Lifespan and reactivation.} Lifespan runs from the first to the last attestation. A lineage attested in the final window is right-censored at the last catalog year for that language. We report the Kaplan--Meier median $L(t)$ for lineages first attested in $t$.

For grid width $h$ in years, let $U_t$ be the set of lineages attested in period $t$. For each member of $U_t$ with an earlier attestation, let $a$ be its last year before $t$ and $b$ its first year in $t$. A lineage enters the set of returning lineages $\mathcal{R}_t$ if
\[
 \lfloor b/h\rfloor-\lfloor a/h\rfloor\geq 3.
\]
Thus $R_{\rm skip}(t)=|\mathcal{R}_t|/|U_t|$ requires two complete empty windows. At $h=200$ this guarantees at least 400 years of silence. The 400-year grid retains the two-window rule, requiring at least 800 years. Period boundaries stay fixed.

\paragraph{Classical reception.} Let $C$ contain lineages with a witness in 100 BCE--100 CE. Let $D_t$ contain lineages with a member idea participating in an argumentative relation (\emph{grounds}, \emph{qualifies}, \emph{opposes} or \emph{elaborates}) in $t$, with both endpoints attested in the same source chunk. Classical participation in argument $J(t)$ and classical reactivation $R_{\rm cl}(t)$ both use all active lineages as the denominator.
\[
 J(t)=\frac{|U_t\cap C\cap D_t|}{|U_t|},\qquad
 R_{\rm cl}(t)=\frac{|U_t\cap C\cap\mathcal{R}_t|}{|U_t|}.
\]
The two Renaissance measures in Figure~\ref{fig:cases}C are $J(t)$ and $A(t)$. The latter is the share of works in $t$ with a directed link from a named classical author to an idea. We identify authors from works dated to 100 BCE--100 CE and require a matching Latin name in the chunk supporting the link. We use $R_{\rm cl}$ only as a supplementary check.

\paragraph{Robustness to parameters.} Tables~\ref{app:tab:params} and~\ref{app:tab:robust} separate membership agreement from the stability of aggregate measurements. Across the four community settings in Table~\ref{app:tab:robust}, correlations with the default cross-community link curve are at least .91. For 32 and 128 clusters, diversity curves correlate with the 64-cluster curve at .92 or above. HDBSCAN yields only two clusters per language and a different trajectory.

Lineage counts depend strongly on the cutoff. At 0.70, 0.75 and 0.80 we obtain 35, 274 and 1,204 Chinese lineages and 85, 525 and 1,656 Latin lineages. Pairwise overlap with the default is low (Jaccard .05 to .14). Yet the survival curves differ from the default by only 2.47 to 4.63 percentage points on average. Aggregate survival is thus less sensitive to the cutoff than individual lineage assignments.

\section{Experimental Details and Results}
\label{app:sec:results}

\subsection{Comparison across LLMs}

\paragraph{Development sample.} Figure~\ref{fig:transfer} and Tables~\ref{app:tab:transfer} and~\ref{app:tab:thr} use the same 164 of 167 development chunks (89 Chinese, 75 Latin). Completeness in Figure~\ref{fig:transfer} refers to the initial selection of chunks with outputs across models and conditions. We kept this set fixed when we reran direct prompting. Unparseable responses count as empty graphs, with all reference objects retained in the recall denominators.

\paragraph{Prompt selection.} All eight LLMs use the same research protocol in the HistCaliper condition. We selected the surrounding task description on the development set. GPT-5.6 Sol uses the concise version (idea $F_1$ of 66.1, versus 56.6 with the detailed version and 59.4 with direct prompting). The other seven use the detailed version. Of the two development baselines, only CoT explicitly requests verbatim excerpts. On the test set both use the same user message (Appendix~\ref{app:sec:protocol}).

GPT-5.6 Sol ranks first by selection score (42.86), followed by DeepSeek V4 Flash (39.84) and Gemini 3.8 Flash (39.81). We selected DeepSeek V4 Flash for its lower cost. Across models, the largest gains over direct prompting are 26.9 points for all entities, 31.7 for relations and 27.1 for idea evidence, calculated before rounding.

\paragraph{Scope of the comparisons.} At $\theta=0.70$, each of the eight LLMs improves over both baselines on all five metrics in Figure~\ref{fig:transfer}B, pooling over languages. The threshold comparison in Table~\ref{app:tab:thr} pools over LLMs within each language. HistCaliper leads in all 70 cells (seven thresholds, two languages, five metrics). At $\theta=0.90$, absolute relation $F_1$ falls to 1.3 in Chinese and 1.7 in Latin. If we instead compare individual models across all seven thresholds, 274 of 280 comparisons favor HistCaliper, with two ties and four losses.

\paragraph{Check on nonempty outputs.} Direct prompting yielded seven unparseable responses and two empty graphs. HistCaliper yielded seven empty graphs. These affected 16 distinct chunks. Restricting all conditions to the remaining 148 chunks (76 Chinese, 72 Latin) preserves all 40 gains at the default threshold and all 70 gains in the language-level comparison. Tables~\ref{app:tab:transfer} and~\ref{app:tab:thr} retain all 164 chunks.

\subsection{Comparison with baselines}

\paragraph{Adaptation of baselines.} All test systems receive the same chunks and run on DeepSeek V4 Flash with the same decoding settings. The schema-guided LLM adds the meanings and directions of the six relations to the direct prompt. ChatIE first identifies the entity and relation types present and then issues one query per type. EDC extracts an open graph, defines its predicates and maps them onto the shared schema. LangExtract receives one annotated development chunk in the language of the input, and one-shot prompting a single worked example in which a person holds an idea. The CIDOC CRM adaptation supplies heritage vocabulary, and the ATR4CH-style pipeline asks in turn for opinion holders, opinions and evidence. Self-consistency draws five outputs from a one-shot prompt whose demonstration is one fully annotated development chunk, and votes over them.

\paragraph{Precision and recall.} Table~\ref{app:tab:full} separates precision from recall. HistCaliper recovers 80.7\% of reference ideas and 51.4\% of reference relations, compared with 47.6\% and 12.5\% for one-shot prompting. Across the ten baselines in Table~\ref{tab:induction}, the highest pooled scores are 58.0 for all entities, 35.3 for idea evidence and 8.5 for relation evidence. HistCaliper gains 6.2, 10.0 and 9.5 points, respectively. The strongest primary baseline on relation $F_1$ scores 16.5, compared with 36.6 for HistCaliper.

\paragraph{Self-consistency diagnostic.} Table~\ref{tab:induction} uses majority voting on normalized names. After inspecting the test outputs, we examined how paraphrasing affects this vote. We reused the five outputs and grouped ideas by their titles and descriptions. We merge two groups only if they share no generation and all cross-group BGE-M3 cosine similarities reach 0.70. We require at least three votes. This change raises idea recall from 7.5\% to 48.5\% and idea $F_1$ from 13.7 to 58.0 (last row of Table~\ref{app:tab:full}).

\subsection{Ablation of protocol modules}

Table~\ref{app:tab:ablation-detail} separates the effects of removing each module by language. Removing source identification lowers person $F_1$ by 26.2 points in Chinese and 16.0 in Latin. Without idea individuation, idea $F_1$ falls by 2.5 and 8.2 points. Without attribution, attribution $F_1$ falls from 40.8 to 18.7 and from 48.8 to 23.2, even as idea $F_1$ rises.

Removing argument reconstruction raises pooled relation $F_1$ from 36.6 to 38.3 (Table~\ref{tab:ablation}) while lowering argumentative relation $F_1$ by 4.6 points in Chinese and 3.9 in Latin. Attribution accounts for 8,492 of the 10,510 test relations, so the pooled score can obscure this loss. Removing evidence grounding lowers idea evidence $F_1$ by 5.7 and 2.8 points and relation evidence $F_1$ by 1.9 and 4.1.

\subsection{Historical propositions}

Figure~\ref{fig:cases} shows trends in 200-year windows. Tables~\ref{app:tab:decl} and~\ref{app:tab:claims} use the exact period boundaries for the two primary measures of each proposition. Bridging and classical reactivation are additional checks.

\paragraph{Tang--Song transition.} Under Leiden at resolution 1, 2,470 of 32,934 Tang relations and 6,883 of 52,491 Song relations cross communities. Adding Louvain at resolutions 0.7 and 1.5 to the four settings in Table~\ref{app:tab:params} gives six partitions. The increase ranges from 4.0 to 5.9 percentage points across them.

Reactivation rises from 9/98 to 22/108 on the 200-year grid. On the 400-year grid it rises from 3/98 to 7/108. The contrast falls from 11.19 to 3.42 points. One returning lineage pairs Xu Xing's proposal on equal prices in the \emph{Mengzi} (\mbox{ZH-C10003}) with Zhu Xi's commentary of 1200 CE (\mbox{ZH-C07941}).

\paragraph{Axial Age.} Both measures start with the 800--200 BCE cohort. For $L$, we compare lineages first attested then with all later lineages. For recurrence $S$, we average $S_w$ over works in that cohort and compare the result with the mean for the next 600 years (200 BCE--400 CE). Both cohorts use the same lag interval $[200,600)$ for $S_w$.

Of the 58 early Latin chunks, 51 come from nine works cataloged under Pseudo-Plato. Their dates refer to the underlying works and cannot establish when the Latin translations circulated. Only two Latin lineages first appear in the early cohort. Moving the cutoff to 100 BCE increases this count to 20 and reduces the Latin median lifespan gap from 75 to 20 years. The Chinese gap changes from 1,347 to 1,355 years. Earlier cohorts have longer potential follow-up even with right censoring.

\paragraph{Renaissance.} The long twelfth century (1050--1250) and the long fifteenth (1350--1525) have 91 and 21 active lineages, respectively. Of these, 39 and nine carry a classical witness. Classical participation in argument rises from 26/91 to 9/21, and links to classical authors appear in 19/88 and 11/34 works. The additional check on classical reactivation shows little change, from 36/91 (39.6\%) to 8/21 (38.1\%). With the later denominator fixed at 21, a change of one in either numerator shifts that share by 4.76 points.

Horace writes \emph{multa renascentur quae iam cecidere} (\mbox{LA-C04955}). Petrarch quotes the line with \emph{que} for \emph{quae} (\mbox{LA-C33670}) and argues that words change while things remain, \emph{mutantur verba, manent res} (\mbox{LA-C33671}).

\section{Error Analysis}
\label{app:sec:failure}

In an audit of an earlier version of \textsc{IdeaGraph-Silver}, we drew a stratified random sample of 600 objects across languages, periods and object types. Two annotators checked the records against their sources and a specialist adjudicated disagreements. Each of the 118 disagreements received one primary category. The counts below describe the distribution of disagreements.

\paragraph{Induction (83).} In 28 cases the evidence span was too broad. For example, a quotation covered both a claim and a separately argued qualification. Another 22 cases merged an idea with its illustration, as when the image of the moon reflected in many waters was grouped with the principle it illustrated. The audit also logged 19 omissions for lack of a supporting span. In one Latin verse passage, the interpretation that signs announce events without causing them was implicit. The annotators found no explicit statement to quote. The remaining 14 cases reversed the direction of a relation. A Ciceronian passage, for instance, presents good faith as the foundation of justice. Reversing the edge changes which idea supports the other.

\paragraph{Representation (20).} Twelve cases linked similar expressions with different meanings in a lineage. Eight merged distinct idioms in a concept cluster. Shared vocabulary, for instance, can bring scholastic questions and monastic commentary into the same cluster.

\paragraph{Dating and metadata (15).} Nine cases placed a work in the wrong time window and six concerned an edition or attribution. Moving a single witness across a window boundary can change whether a lineage counts as reactivated.

These historical audit counts describe error types only. They do not estimate the accuracy of the current graph. Table~\ref{app:tab:full} reports extraction precision and recall against \textsc{IdeaGraph-Gold}.

\section{Limitations and Ethical Scope}
\label{app:sec:limits}

\paragraph{Evidence.} Two passages may share a concept cluster or lineage because they use similar language. A gap in attestation can reflect a gap in the surviving record. Establishing borrowing or influence requires independent historical evidence.

\paragraph{Evaluation.} Prompt choice and LLM selection use the same development set. The cross-model results therefore describe performance under the selected prompts. The benchmark and protocol share editorial criteria. Independent annotations could test how well the protocol transfers to other readings.

\paragraph{Data.} Both corpora are canonical, elite and public, and underrepresent oral and vernacular traditions. LLMs may have seen the texts and later scholarship during pretraining, which source grounding limits without removing.

\paragraph{Use.} Differences in coverage reflect what survived and what was cataloged. We interpret each period contrast within its corpus. The early Latin sample, in particular, cannot establish a chronology of reception in Latin.

\end{document}